# gender-predict: An open, offline tool for inferring gender from full names, with documented error across 40 countries

Guglielmo Pescatore[1*], Greta Iapalucci[1]

[1] Department of the Arts, University of Bologna, Bologna, Italy

* Corresponding author

E-mail: guglielmo.pescatore@unibo.it (GP)

ORCID: GP 0000-0001-5206-6464; GI 0009-0007-5782-8887

## Abstract

Research on gender inequality often relies on data that record names but not gender, which must then be inferred. The tools available are commercial services, open dictionaries of given names and large language models; each has limitations of cost, coverage, confidentiality or reproducibility, and their error is seldom documented in the detail that an analysis needs. We present gender-predict, an open tool that infers a binary gender label from a person's full name with a small character-level neural network, runs offline on a personal computer and is distributed with a fixed, versioned model. We evaluated it on a gold standard of 97,273 persons from 40 countries built from Wikidata and validated by hand on a sample, on public registers of Italy, France and Brazil, and on published benchmarks, alongside two dictionaries, a commercial service and five language models. On the gold standard the error is 2.8% (1.3% in 25 Western countries, 5.7% in the other 15), and 0.6% on Italian municipal administrators. This is in the range of a leading commercial service and of the best local language model, and below the dictionaries. Two hosted language models are more accurate, by 0.5 and 1.2 points, but not significantly so for persons without a Wikipedia page, which is consistent with their partly recognising known persons. The family name reduces the error by about 30%, mainly because it indicates the language in which to read the given name. Errors concentrate on rare and ambiguous names and on East Asian names, and on the gold standard women are classified as men about twice as often as the reverse; we show how this biases an estimated share of women and when a correction by error rates helps. The tool, the gold standard and the answers of the systems compared on it are openly available.

## Introduction

Many of the data on which research on gender inequality relies do not record gender. Lists of authors, patent holders, candidates, company directors or film and television credits give a name and little else, and the gender of each person has to be inferred from it. Name-based inference is now routine in bibliometrics, in the social sciences and in studies of the cultural industries [1–4]. In research on film and television production, for instance, a study of a century of American cinema assigned the gender of directors, producers and writers by combining a dictionary of given names with pronouns and other signals found on the web [5], and our own studies of Italian and European television series relied on a commercial service [6,7].

A researcher who needs to infer gender from names can choose among three families of tools, each with limitations that matter for research. Commercial services such as Gender API, Genderize and NamSor are accurate on many populations [8–10], but they charge a fee beyond a small free quota, they require sending the names of the persons under study to a third party, and their answers can change from one query to the next, which makes a result hard to reproduce [11]. Open dictionaries of given names can be used offline and at no cost, but they leave unclassified the names they do not contain, which are many outside the countries they were built for [1,12]. Large language models have recently been shown to match or exceed the commercial services on several benchmarks [13–15], and models that can be run locally have been evaluated as well [16]; but the most accurate ones are again hosted services, tied to a version that is eventually withdrawn, and their accuracy has mostly been measured on public figures, whom a model may recognise rather than classify from the name [17].

Whatever the tool, the inferred gender is a measurement with error, and the error is neither small everywhere nor evenly distributed. It is several times higher for names of East Asian origin than for European ones [1,9,10], and it can differ between women and men [2]. An error that differs by group and by gender propagates to the quantities that studies report, such as the share of women in a profession, and it does so in ways that depend on the population examined [2,18]. A tool intended for research should therefore come with a description of its error that is detailed enough to judge an estimate: by country, by direction, and for populations that resemble those to which it will be applied.

This article presents gender-predict, an open tool that infers a binary gender label from a person's full name, and documents its error. The tool is a small character-level neural network with a set of rules and tables around it. It reads the given name and the family name together, on the hypothesis, already advanced by Hu et al. [19], that the family name indicates the language in which the given name should be read: Andrea is a man's name in Italy and a woman's name in most other countries. It runs on a personal computer without a network connection, its model is fixed and versioned, and it is distributed with its weights under an open licence.

The article makes four contributions. First, it describes the tool and the published model. Second, it introduces a gold standard of 97,273 persons from 40 countries, built from Wikidata and validated by hand on a sample. Third, it compares the tool, on that gold standard and on public registers of persons who are not publicly known, with open dictionaries, with the current version of a commercial service and with hosted and local language models, and it examines how much of the advantage of the language models depends on how well known the persons are. Fourth, it analyses the structure of the error (by country, by frequency and ambiguity of the name, by direction, and with and without the family name) and derives from it recommendations for the use of the predictions in aggregate, including when a correction of an estimated share is advisable and when it is not.

The label that the tool predicts is the gender most commonly associated with a name. It is not a person's gender identity, which a name cannot establish and which is not limited to two categories [2,20,21]. We return to the consequences of this in the Discussion.

## Related work

**Benchmarks of name-based gender inference.** Santamaría and Mihaljević [1] compared five services on 7,076 names, 5,779 of them with a manually assigned gender, with measures, taken from Wais [22], that separate wrong answers from names left unclassified and that most later studies adopted. Later evaluations concern Swiss physicians [8], Chinese given names in pinyin, more than half of which were misclassified or unclassified [12], the authors of clinical trials [9] and marathon runners from 137 countries with self-reported gender [10]. Lockhart et al. [2] compared the predictions of a service with the gender that scholars reported in a survey, and found an error 3.5 times higher for women than for men, reaching 43% for Chinese women. Van Buskirk et al. [23] proposed an open classifier that combines 36 public sources of name frequencies.

**Models that read the characters of the name.** Dictionaries and services based on frequencies cannot answer for a name they have not seen. Models that read the characters can, and several have been proposed for single languages [24–26]. The closest precedent to our work is Hu et al. [19], who trained character-level models on the names of users of a web service and showed that using the family name with the given name improved the result, in particular for names borne by both genders. Their data are proprietary and their analysis does not distinguish countries. Torvik and Agarwal [27] inferred the ethnicity of authors from their names and conditioned gender on it; NamSor, among the commercial services, uses given name and family name.

**Names of East Asian origin.** Romanisation removes part of the information that Chinese characters carry about gender, and both open resources and dedicated models have been developed for Chinese names in characters and in pinyin [11,28–30]. For Japanese and Korean names the evidence is sparser [31,32].

**Language models.** Among the comparisons of language models with commercial services cited above [13–16], Alexopoulos et al. [15] also compared Olympic medallists with the other athletes to assess the effect of celebrity. Pipal et al. [33] showed that language models decline to answer selectively and that this affects downstream estimates. It is documented for other attributes that language models associate names with particular persons: their knowledge of an entity depends on how often it occurs in the training data [34], their recognition of scientists is linked to the presence of a Wikipedia page [35], and memorised individuals have been reported in a study of nationality inferred from the names of persons in Wikipedia [17]. We are not aware of a study that relates the accuracy of gender inference to how well known the persons are and compares it with that of tools that only read the name.

**Error and aggregate estimates.** Counting the labels of an imperfect classifier gives a biased estimate of a proportion; the bias, and its correction from the two error rates, are known from epidemiology [36] and from the literature on quantification [37]. Antonoyiannakis et al. [18] proposed a method that estimates the gender composition of a group from the distribution of its given names. We are not aware of an application of the correction by error rates to gender shares estimated from names, nor of an assessment of when it helps.

**Critiques.** Inferring a binary gender from names has been criticised on methodological and ethical grounds: it misgenders individuals, cannot represent non-binary identities, and distributes its errors unequally [2,21,38]. Dong and Wang [20] distinguish the prediction of the gender of individuals, which they consider illegitimate, from imputation for the purpose of aggregate measurement, which can yield valid measurements. The use we propose for the tool is of the second kind.

# Materials and methods

## The tool

The gender-predict package, written in Python, assigns a binary gender label to a person from the full name. It is built around a character-level neural network and a small set of rules and tables that decide when the network is asked, what it is shown, and how its answer is reported (Fig 1). The package runs on a CPU, needs no network connection, and is distributed under the GPL-3.0 licence with its model weights. All results refer to the model published with version 4.0 of the package (evaluated with release 4.0.0; the model and its predictions are unchanged in the subsequent maintenance releases) [39].

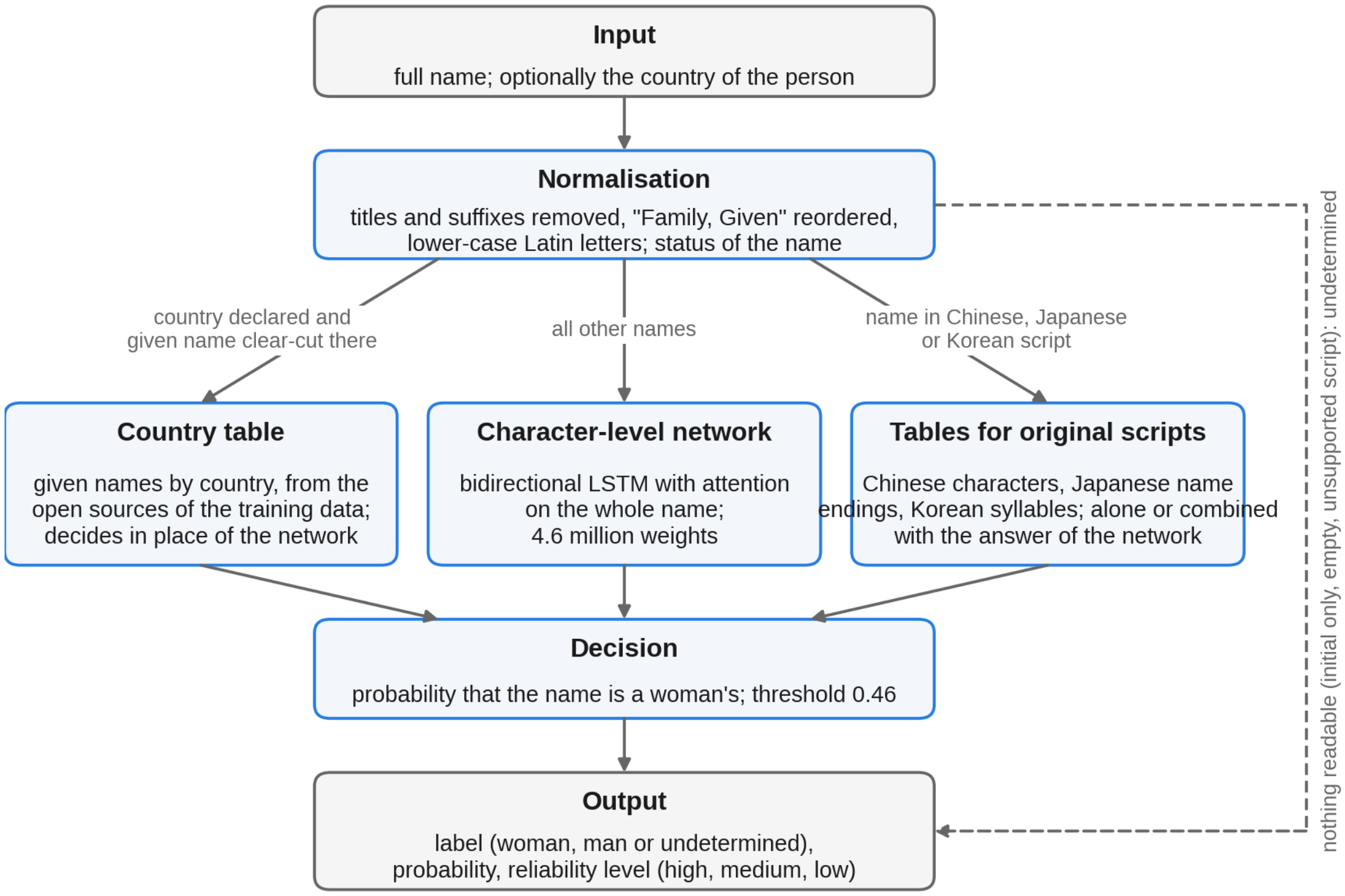

**Fig 1. Structure of the tool.** A name is normalised and then read by the character-level network; tables decide or contribute for names in Chinese, Japanese or Korean script and, when the country is declared, for given names that are clear-cut in that country. Names in which nothing can be read are returned as undetermined.

### Name normalisation

A single function prepares every name, both when the training data are built and when a prediction is requested, so that the network never sees a form it was not trained on. It removes titles, suffixes and text in brackets, reorders names written as "Family name, Given name", and returns a lower-case string of the letters a–z, hyphen, apostrophe and space. When there is nothing the network can read (an empty string, a given name reduced to an initial, a script that is not handled) the tool answers "undetermined" instead of predicting.

## Model

The network reads the normalised full name as one sequence of at most 48 characters. Characters are embedded in 64 dimensions and passed to a three-layer bidirectional LSTM with hidden size 256, followed by multi-head attention pooling with eight heads. The pooled representation is concatenated with two groups of hand-built features (embeddings of the last three character n-grams of the first word and of the rest of the name, and four phonetic indicators), and passed to two fully connected layers with batch normalisation and dropout (0.35) and to a single output unit. The model has 4.6 million weights. The output is the probability that the name belongs to a woman; names with a probability of at least 0.46 are labelled as women. The threshold was set where the error rates for women and for men are equal on a held-out split of the training file.

An earlier version of the model encoded the first word and the rest of the name with two separate networks. Reading the whole name as one string gave lower error with half the weights; the comparison is reported in S2 Text.

## Training data

The model was trained on 6,966,710 names with a binary gender label (35.8% women) from five sources: 4,702,678 persons from the IMDb name file, whose gender was derived from the profession field (actor or actress); 1,362,758 persons from Wikidata with separate given-name and family-name statements; 518,925 Wikidata persons from 47 countries outside the Western group (defined below) whose name was taken from the label of the person; 304,572 persons from public registers of elected officials and candidates in Italy, France and Brazil; and 77,777 Olympic athletes [40]. Every person in the evaluation sets described below, and every person bearing the same full name as one of them, was removed from the training data. The evaluation sets built from Wikidata, the registers and the Olympic dataset therefore contain other persons from the same sources as the training data; only the published benchmarks come from other sources.

The IMDb file comes from the non-commercial datasets that IMDb makes available for download and is not redistributed; the other sources are open data (see the Data availability statement).

## Training

The file was split at random into training, validation and test parts (81%, 9% and 10%), stratified by gender. The network was trained for 20 epochs with the AdamW optimiser (weight decay $10^{-5}$), a cosine learning-rate schedule with five warm-up epochs, batches of 1,024 names, binary cross-entropy loss and gradient clipping at 1.0. In 6% of the cases a name was altered by one random character-level edit (a substituted, doubled or swapped character).

The published model was trained by distillation. Three models of the same architecture were first trained on the labels alone with early stopping and different random seeds. The published model was then trained on a target equal to the mean of the label and of the average probability given to the name by the three models. Training took about 80 minutes on one consumer GPU (NVIDIA RTX 4090). The complete configuration is in the model folder of the repository, and the effect of each choice is reported in S2 Text.

### Names in their original script

Greek and Cyrillic names are romanised with transliteration tables and then treated like any other name. For Chinese, Japanese and Korean names the romanised form loses information that the original script carries, so the characters are used directly. For a Chinese name, a table of the association of each character of the given name with gender, derived from the Comprehensive Chinese Name Corpus [41], is combined with the network's answer on the pinyin form. For a Japanese name the answer comes from a table of the last two characters of the name. For a Korean name in hangul, a table of the last two syllables of the given name is combined with the network's answer on the romanised form. Names in other scripts are returned as undetermined. Details are in S3 Text.

### Optional country and reliability level

The same given name can belong to different genders in different countries. When the user declares the country of the person and the given name is clear-cut in that country (borne by at least five persons in the open sources of the training data, at least 95% of them of one gender), a table decides in place of the network; in every other case the network's answer is kept.

Each prediction carries one of three reliability levels (high, medium, low), which combine the distance of the probability from the threshold with how often and how ambiguously the given name occurred in the training data. The rules are in S4 Text.

### Speed and reproducibility

On a desktop computer the package processes about 1,400 names per second on the CPU (24 threads) and 42,000 on the GPU. The repository includes regression tests that fix the output of the published model on a set of 326 names, so that any change in normalisation, tables or model loading is detected.

## Evaluation data

Table 1 lists the evaluation sets.

**Table 1. Evaluation sets.**

| Set | Persons | Women (%) | Source of the gender label | Name available |
| --- | --- | --- | --- | --- |
| Gold standard: Wikidata persons, 40 countries | 97,273 | 48.2 | Wikidata "sex or gender" statement | given and family name |
| Gold standard, sample for hosted systems | 10,000 | 50.0 | as above | given and family name |
| Wikidata persons, 32 further countries | 8,046 | 50.1 | as above | given and family name |
| Wikidata persons, 47 countries outside the Western group | 13,934 | 50.2 | as above | name as in the person's label |
| Italian municipal administrators, 2025 | 107,431 | 34.3 | administrative record | given and family name |
| French elected | 20,000 | 47.9 | administrative record | given and family |

| Set | Persons | Women (%) | Source of the gender label | Name available |
| --- | --- | --- | --- | --- |
| officials | | | | name |
| Brazilian candidates, 2022 | 4,391 | 33.7 | administrative record | given and family name |
| Olympic athletes | 23,043 | 28.0 | competition record | given and family name |
| Santamaría and Mihaljević [1] | 5,779 | 34.1 | manual labelling by the authors | full name |
| HemOnc clinical trialists | 32,968 | 34.6 | mixed (see text) | given name only |
| Swiss physicians | 6,131 | 50.3 | recorded in the source databases [8] | given name only |

## Gold standard

The gold standard was built from Wikidata, extracted on 10 November 2026. Eligible persons have a "sex or gender" statement equal to male or female, exactly one given-name statement and one family-name statement, and a country of citizenship among 40 countries. For each country we drew at random the same number of women and of men (from 242 to 1,500 per gender, depending on availability), for a total of 107,498 persons. Persons whose statement has any other value were excluded because the task evaluated here is binary. The reference label is the gender stated in Wikidata for the person and does not derive from the name. Of these persons, 10,225 have an IMDb identifier present in the IMDb training file and, instead of being removed from the training file, were excluded from all evaluations, which leaves 97,273 persons (48.2% women). For the systems that are queried through a paid or rate-limited service we drew a sample of 10,000 persons, 125 women and 125 men per country (the 10,000-person sample).

The gold standard was also used during the development of the published model, to choose among alternatives (S2 Text). It is therefore not a held-out test in the strict sense, and differences of a few tenths of a point between systems on it should not be over-interpreted.

For the analysis we divide the 40 countries into two groups. The first (25 countries, here called Western) comprises the countries of the European Union and of Western and Northern Europe in the set, the United States, Canada, Australia and New Zealand; the second (15 countries) comprises Argentina, Brazil, China, Egypt, India, Indonesia, Iran, Israel, Japan, Mexico, Nigeria, Russia, South Africa, South Korea and Turkey. The division is conventional and the two groups are not homogeneous: the second ranges from countries with an error below 1% to China, where it exceeds 20% (see Results); the results by country are in S2 Table.

The gold standard has known limitations. Its persons are notable enough to have a Wikidata item; names are in a canonical form, cleaner than in most working data; given name and family name are in Western order even for countries that use the reverse order; and citizenship is only a proxy for the linguistic area of a name.

## Manual validation of the gold standard

To estimate how many disagreements between a system and the gold standard are errors of the gold standard, one of us (GI) checked by hand 400 persons from the 10,000-person sample: the 340 on whom an earlier development version of the model (not the previous production model) disagreed with the gold standard and 60 on whom it agreed, in random order and without seeing either the gold label or the model's answer. For each person the gender was established from a source independent of the Wikidata statement (the text of an encyclopaedia entry, pronouns, an official profile), or marked as not verifiable when no such source was found. The check was made by a single annotator, and with 60 controls it can exclude only an error rate above about 5% among the labels on which the model and the gold standard agree. The procedure is described in S1 Text.

### Other sets

Three sets come from public registers in which sex is recorded administratively: the Italian municipal administrators in office on 31 December 2025 (Ministry of the Interior [42]), a sample of French elected officials (Répertoire national des élus [43]) and candidates in the 2022 Brazilian elections (Tribunal Superior Eleitoral [44]). They consist of persons who are, with few exceptions, not publicly known. For the language models we used a sample of 10,000 of the Italian administrators. A fourth set consists of Olympic athletes [40], who are public figures like the persons of the gold standard.

Three published benchmarks allow a comparison with commercial services on the same names without querying them again: the 5,779 authors of Santamaría and Mihaljević [1], for which Domínguez-Díaz et al. [13] published the answers of NamSor and Gender API collected in February 2024 and those of two versions of ChatGPT; and the HemOnc clinical trialists and Swiss physicians distributed by VanHelene et al. [9], with the answers of Genderize and Gender API collected in November 2023. In the last two sets only the given name is available, and the HemOnc labels were in part derived from the names themselves [9]. A fourth published file, with the answers of three services on 11,999 marathon runners collected by Sebo et al. [10] in January 2026, does not contain the names and is used only to compare the services with one another.

## Systems compared

We compared gender-predict with four families of systems.

*Open offline tools.* gender-guesser 0.4.0, a dictionary of given names with optional country [45], and the World Gender-Name Dictionary 2.0 (WGND 2.0) [46], for which we took the majority gender of the given name, overall or in the declared country.

*A commercial service.* NamSor (API version 2) [47], queried on 18 November 2026, with and without the country, with given name and family name in separate fields (as the provider recommends when the parts are known).

*Hosted language models.* GPT-6.1 Sol (version of 29 September 2026) and GPT-4o (version of 20 November 2024), queried through the Azure OpenAI service between 11 and 19 November 2026. Each model was run once on each set; the variability of its answers between runs was not measured.

*Local language models.* Gemma 3 27B, Llama 3.1 8B and Mistral Nemo 12B, run with Ollama on one RTX 4090 at temperature 0.

All language models received the same instruction, which follows the one-letter protocol of Domínguez-Díaz et al. [13]: to answer with a single letter, f or m, for the gender most commonly associated with the name, choosing one of the two even when unsure. In the condition with the country the sentence "Country of citizenship: …" was added to the name. Prompts, parameters and the answers of every system are in S5 Text and in the data deposit.

We also report the previous production model of the tool (V4-R1, June 2025), evaluated with the same procedure.

## Measures

For each system and set we report the share of names left undetermined; the error rate on the names that are determined; and the forced-choice error, in which an undetermined name counts as half an error, which is the expected result of answering at random. We report separately the share of women classified as men (F→M) and of men classified as women (M→F), because the two errors have different consequences for an estimated share. Confidence intervals of error rates are 95% Wilson intervals; they treat the persons as independent and, since errors cluster on given names, are somewhat too narrow. Differences between two systems on the same persons are paired differences with their normal-approximation interval.

For the use of the predictions in aggregate we compare the true share of women in a set with the share estimated by counting the predicted labels, and we evaluate the correction of Rogan and Gladen [36], $p = (q - b)/(1 - a - b)$, where $q$ is the estimated share, $a$ the F→M rate and $b$ the M→F rate.

To examine whether language models benefit from recognising the person, we counted for each person in the 10,000-person sample the pages that Wikipedia and its sister projects, in any language, devote to the corresponding Wikidata item, and report by number of pages the error of each system and its paired difference from that of gender-predict.

To measure what the family name contributes, we evaluated the model on four versions of each name: the full name; the given name alone; the given name with the family name of another person of the same country; and the given name with the family name of a person of another country. Family names were exchanged with one random permutation, regardless of gender; the model is the published one, not a model trained on given names alone.

## Ethics statement

The study uses public data on public figures and on holders of, or candidates for, public office, and published benchmark data; it involved no interaction with human participants. The tool predicts a binary label associated with a name. It does not establish a person's gender identity, and its output should be used for aggregate analysis, not to label individuals.

## Use of artificial intelligence tools

The authors used Claude (Anthropic), an AI assistant, to develop the software, to write and refactor the training and analysis code, to run the analyses, to draft and revise passages of the manuscript and of its supporting information, and to check the quantitative statements in the text against the logs and result files of the project. Elicit was used to assist the literature search. Every quantitative result reported in this article is produced by the analysis code, which is deposited with the data, and the behaviour of the software is fixed by the regression tests included in the repository. The bibliographic data of every reference were checked by the authors against the publisher's page or the original source, and the content attributed to each cited work against its text. The authors directed the work, reviewed and edited all the content, and take full responsibility for the content of the article. The language models evaluated in the study are objects of the comparison and were not used to produce the analyses or the text.

# Results

## Quality of the gold standard

All 60 control persons were confirmed by the manual check. Of the 340 disagreements, 294 were confirmed, 12 had a wrong gender in the gold standard and 34 could not be verified against an independent source. Among the verifiable disagreements the gold standard was therefore wrong in 3.9% of cases (12 of 306; 95% interval 2.3–6.7%); the others are errors of that version of the model. The 12 wrong labels are evenly divided between the two directions, and eight of them concern common, unambiguous given names, which points to data-entry errors in Wikidata.

Agreement among systems is not evidence against a label. On the 71 persons for whom all five language models contradicted the gold standard, the gold standard was right in 53 of the 62 verifiable cases (85%).

We kept the gold standard as extracted and publish the 12 corrections with it (S3 Table). Applying them lowers the forced-choice error of every system on the 10,000-person sample by about 0.1 percentage points and leaves their order unchanged. Because only disagreements with one model were checked, this is a lower bound on the effect for the systems whose errors overlap less with that model's.

## Accuracy of the model

Table 2 reports the error of the published model on the evaluation sets. On the gold standard the model leaves 0.37% of the names undetermined and is wrong on 2.83% of the others (95% confidence interval 2.73–2.94). The error is 1.28% in the Western group and 5.72% in the other countries. Women are classified as men (3.74%) about twice as often as men are classified as women (1.99%). Declaring the country lowers the error to 2.61%.

On the registers the error is lower: 0.60% for the Italian municipal administrators, 1.02% for the French elected officials and 1.69% for the Brazilian candidates. The asymmetry observed on the gold standard is not general: among the Brazilian candidates the two rates are close (1.62% and 1.72%), and for the Italian administrators the direction is reversed, with men classified as women (0.76%) more often than the reverse (0.28%), because of masculine given names that are feminine in other languages. Six names (Andrea, Michele, Simone, Rosario, Daniele, Nicola) are borne by 5,886 men in the set, and 6.68% of them are classified as women. With the country declared the error on the whole set falls to 0.22%, and to zero on those six names.

**Table 2. Error of gender-predict 4.0 on the evaluation sets (percent of the determined names).**

| Evaluation set | Persons | Undetermined | Error (95% CI) | F→M | M→F | Error with country |
| --- | --- | --- | --- | --- | --- | --- |
| Gold standard, 40 countries | 97,273 | 0.37 | 2.83 (2.73–2.94) | 3.74 | 1.99 | 2.61 |
| – Western | 63,179 | 0.14 | 1.28 (1.20– | 1.63 | 0.96 | 1.10 |

| Evaluation set | Persons | Undetermined | Error (95% CI) | F→M | M→F | Error with country |
| --- | --- | --- | --- | --- | --- | --- |
| group | | | 1.37) | | | |
| – other countries | 34,094 | 0.80 | 5.72 (5.48–5.97) | 7.72 | 3.89 | 5.42 |
| Wikidata, 32 further countries | 8,046 | 0.39 | 5.73 (5.24–6.26) | 7.23 | 4.22 | 5.61 |
| Wikidata, 47 countries outside the Western group, name from label | 13,934 | 0.51 | 9.75 (9.27–10.26) | 13.14 | 6.34 | 9.69 |
| Italian municipal administrators | 107,431 | 0.00 | 0.60 (0.55–0.65) | 0.28 | 0.76 | 0.22 |
| French elected officials | 20,000 | 0.00 | 1.02 (0.89–1.17) | 1.24 | 0.82 | 0.85 |
| Brazilian candidates | 4,391 | 0.00 | 1.69 (1.34–2.11) | 1.62 | 1.72 | 1.62 |
| Olympic athletes | 23,043 | 0.01 | 3.11 (2.90–3.34) | 5.52 | 2.18 | – |
| Santamaría and Mihaljević [1] | 5,779 | 0.00 | 4.72 (4.21–5.30) | 6.61 | 3.75 | – |

Three training runs of the same model with different random seeds gave 2.83%, 2.84% and 2.83% on the gold standard. With the same procedure the previous production model had an error of 3.93% on the gold standard (F→M 5.87%, M→F 2.12%) and 1.35% on the Italian administrators. The error varies widely by country (Fig 2; values in S2 Table): it ranges from 0.16% for the Czech Republic to 22.6% for China, and is below 1% in 15 of the 40 countries and below 2% in 23. In 33 countries women are classified as men more often than the reverse.

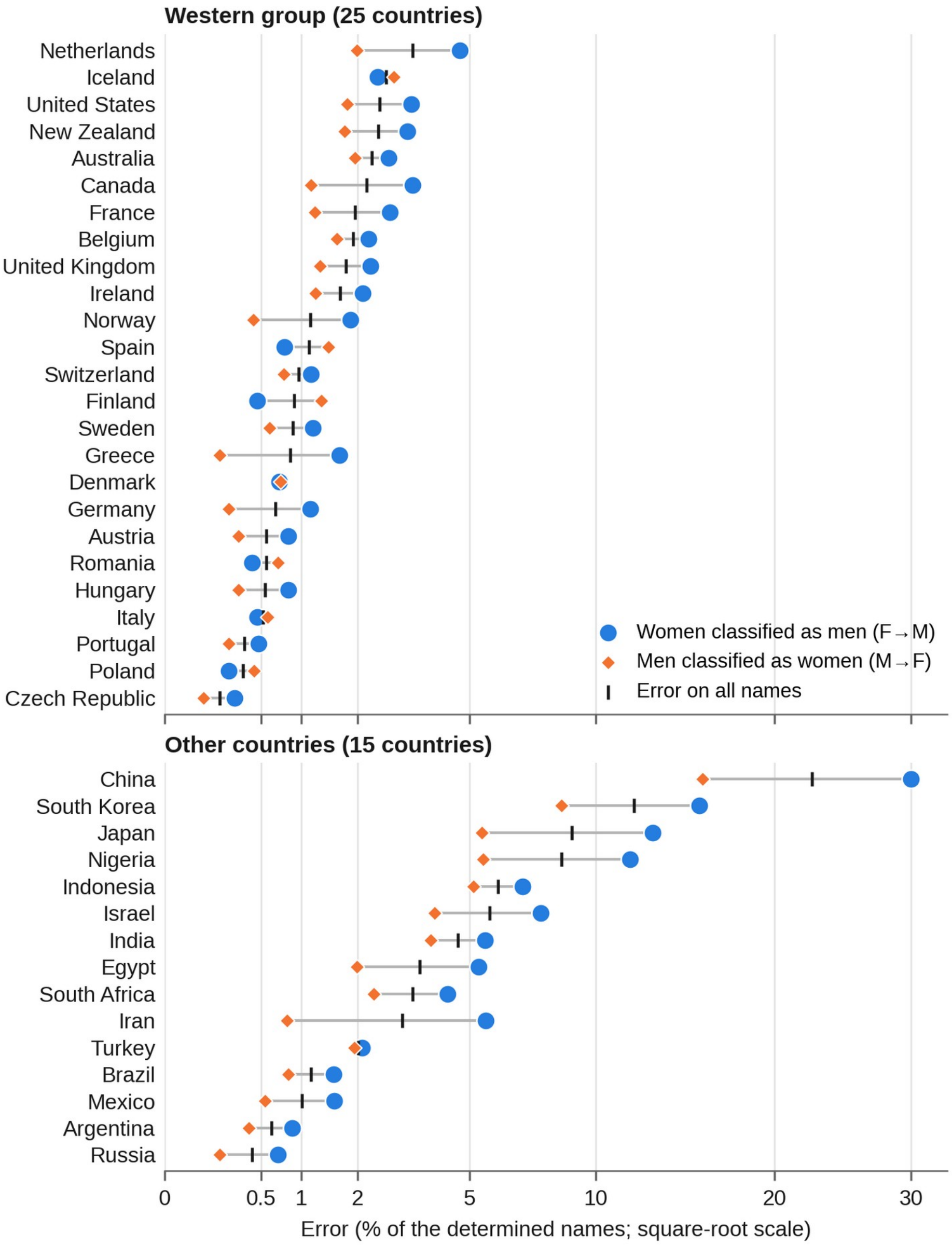

**Fig 2. Error of gender-predict 4.0 by country on the gold standard.** For each country: error on all determined names (vertical tick), rate of women classified as men (circle) and of men classified as women (diamond). Upper panel: Western group; lower panel: other countries. No country declared. The horizontal axis is on a square-root scale.

The reliability level separates the predictions well. On the gold standard 72.0% of the predictions are "high", with an error of 0.33%; 23.0% are "medium", with 3.9%; and 5.0% are "low", with 34.0%. More than half of all the errors fall in the "low" level.

## Comparison with other systems

Table 3 compares the systems on the 10,000-person sample of the gold standard. The two hosted language models have the lowest forced-choice error (GPT-6.1 Sol 1.76%, GPT-4o 2.42%). They are followed by

gender-predict (2.94%, 95% interval 2.61–3.26), Gemma 3 27B (3.03%, 2.69–3.37) and NamSor (3.23%, 2.88–3.58), whose intervals overlap, and by the two smaller local language models. The two dictionaries follow at a distance, mainly because of the names they do not cover: gender-guesser leaves 14.7% of the names undetermined. With the country declared the error of both dictionaries rises to 11.7%.

**Table 3. Forced-choice error on the sample of the gold standard (10,000 persons), without and with the country declared, with time and cost of processing 10,000 names.**

| System | Type | Error, no country | Error, with country | F→M | M→F | Time | Cost (USD) |
|---|---|---|---|---|---|---|---|
| GPT-6.1 Sol | hosted language model | 1.76 | 1.58 | 2.44 | 1.08 | 14 min | 2.4 |
| GPT-4o | hosted language model | 2.42 | 2.40 | 3.42 | 1.42 | 37 min | 2.0 |
| gender-predict 4.0 | neural network, offline | 2.94 | 2.70 | 3.53 | 1.91 | 7 s (CPU) | 0 |
| Gemma 3 27B | local language model | 3.03 | 3.02 | 3.56 | 2.50 | 15 min (GPU) | 0 |
| NamSor | commercial service | 3.23 | 2.96 | 4.16 | 2.30 | 22 s | 19 |
| Llama 3.1 8B | local language model | 3.27 | 3.49 | 2.72 | 3.82 | 3 min (GPU) | 0 |
| Mistral Nemo 12B | local language model | 3.65 | 3.41 | 1.98 | 5.32 | 4 min (GPU) | 0 |
| gender-predict, previous model | neural network, offline | 3.88 | 3.30 | 5.56 | 2.20 | 6 s (CPU) | 0 |
| WGND 2.0 | dictionary, offline | 4.50 | 11.67 | 4.27 | 2.71 | 1 s | 0 |
| gender-guesser | dictionary, offline | 8.69 | 11.70 | 1.63 | 1.49 | 1 s | 0 |

F→M and M→F are on the determined names, without country. Times of the hosted models depend on the number of parallel requests (80 for GPT-6.1 Sol, 8 for GPT-4o). The cost of NamSor is the monthly plan that covers 10,000 names. The half-width of the 95% interval of the forced-choice error is between 0.25 and 0.45 points for every system.

The difference between NamSor and gender-predict is small and at the limit of statistical significance. With an undetermined name counted as half an error the paired difference is 0.29 percentage points (95% CI −0.03 to 0.62); on the 9,955 names that both systems determine it is 0.38 points (0.06 to 0.70). It is not uniform across countries, where the samples are small (250 persons): the overall difference depends on Korean names, on which NamSor is wrong in 28.8% of cases against 12.0%, for reasons that we did not investigate; without South Korea the difference is −0.13 points. With the country declared the picture is the same (2.96% against 2.70%).

On the sample of 10,000 Italian administrators GPT-6.1 Sol is the most accurate system (0.19%), followed by gender-predict (0.64%) and GPT-4o (0.67%). The three local language models have errors between 5.2% and 6.7%: they classify as women most of the men named Andrea, Simone or Nicola, even when the country is declared. With the country declared, gender-predict (0.19%) is close to GPT-6.1 Sol (0.11%). NamSor was not queried on this sample.

### Commercial services on published answers

On the benchmark of Santamaría and Mihaljević [1], with the answers published by Domínguez-Díaz et al. [13] (S4 Table), the forced-choice error of gender-predict is 4.81%, against 6.70% for Gender API and 7.03% for NamSor; the paired differences are 1.89 points (95% CI 1.31–2.46) and 2.21 points (1.57–2.86). The answers of GPT-4o published by the same authors (May 2024) are lower by 0.93 points (0.45–1.40). Genderize, queried on the given names of the same persons in November 2023 [9], has 6.49%. The value of gender-predict differs slightly from Table 2 because the names are used here as written in the published file.

On the two sets that contain only given names the tool has no such margin. On the HemOnc trialists gender-predict (3.14%) lies between Genderize (2.84%) and Gender API (3.30%), and on the Swiss physicians Gender API is more accurate (1.74% against 2.50%). The three comparisons differ in population as well as in the form of the name, so they do not isolate the effect of the family name, which is measured directly below.

A more recent comparison of the three services exists: Sebo et al. [10] queried them in January 2026 on 11,999 marathon runners with self-reported gender. The published file contains the answers of the services but not the names of the runners, so the tool could not be run on that set. From the file we computed a forced-choice error of 4.8% for NamSor (given and family name), 7.9% for Genderize and 8.5% for Gender API (0.4%, 2.4% and 2.3% on the European runners). We report these figures because they show how much the level of the error depends on the population: for names of the same country, NamSor is wrong far less often on the runners than on the persons of the gold standard (France 0.06% against 3.2%; United Kingdom 0.3% against 2.4%; Japan 0.3% against 4.8%).

## Recognition of known persons by language models

Because the persons of the gold standard are notable, a language model may recognise some of them instead of inferring the gender from the name. Fig 3 shows the error by number of Wikipedia pages of the person (values in S1 Table). The 2,698 persons without any page are the hardest for every system (3.50% for gender-predict, 3.63% for NamSor, 3.19% for GPT-6.1 Sol and 3.97% for GPT-4o), and neither hosted model differs significantly from gender-predict (−0.32 points, 95% CI −0.85 to 0.22, and +0.46 points, −0.11 to 1.04). On the persons with four pages or more the two hosted models are lower than gender-predict by 2.35 and 1.96 points. Between the first and the last band their advantage thus grows by 2.0 points (1.2 to 2.9) and 2.4 points (1.6 to 3.3), whereas the difference between NamSor and gender-predict, the two systems that only read the name, does not change significantly (−0.4 points, −1.3 to 0.5).

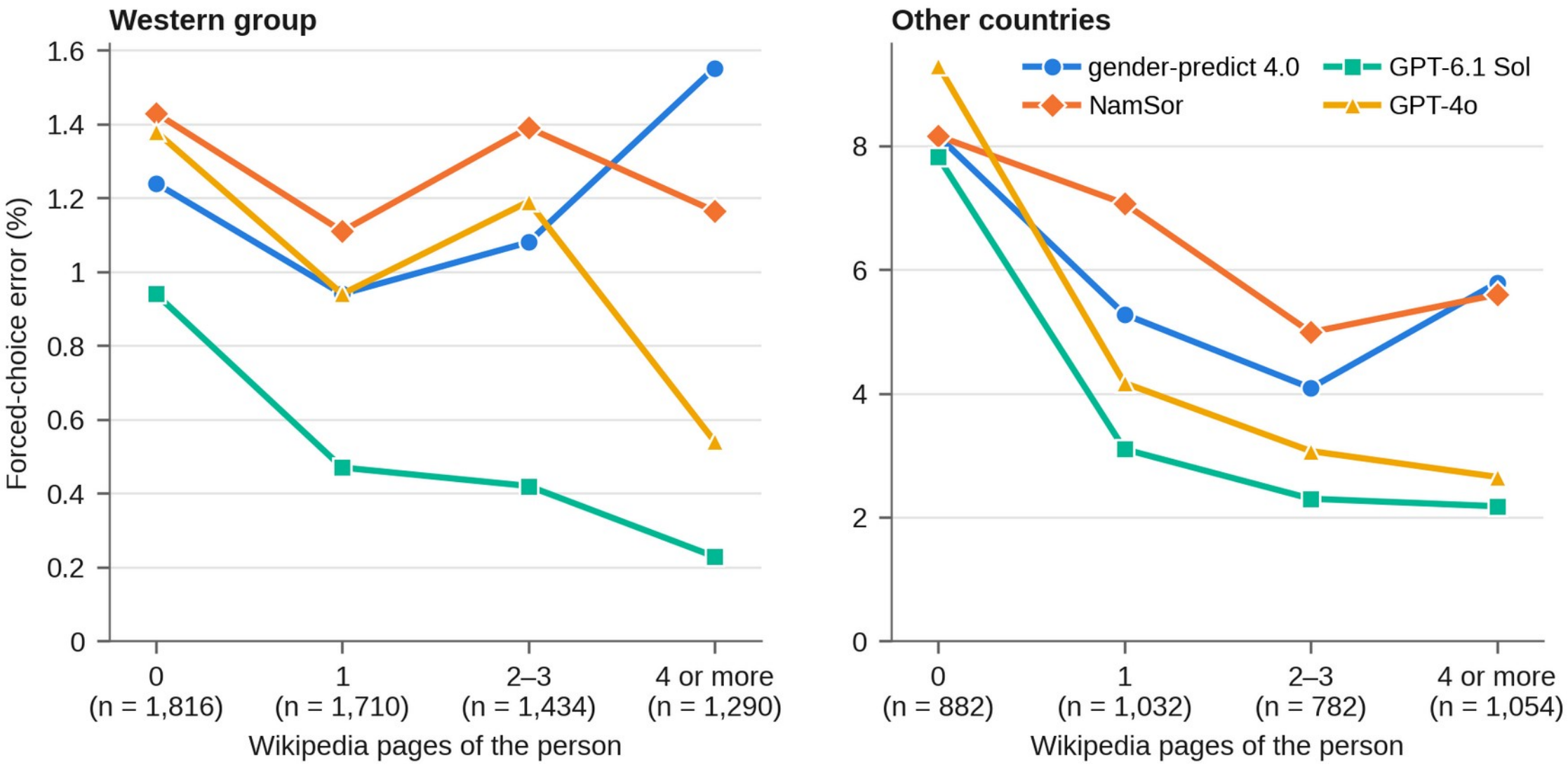

**Fig 3. Forced-choice error by number of Wikipedia pages of the person.** gender-predict 4.0, NamSor and the two hosted language models on the 10,000-person sample of the gold standard, no country declared, for the two groups of countries. Pages are those of Wikipedia and its sister projects linked to the person. The vertical scales of the two panels differ; the number of persons in each band is given under the axis.

The better-known persons of the sample come more often from the other countries than from the Western group (33% of the persons without pages, 52% of those with ten or more), so the comparison was repeated within each group. The advantage of the hosted models grows in both (GPT-6.1 Sol: 1.0 points in the Western group and 3.3 in the other countries; GPT-4o: 1.2 and 4.3; all four intervals exclude zero). The error of gender-predict is itself not constant across the bands (in the other countries it is 8.2% without pages and between 4.1% and 5.8% in the other bands), which is why we compare the systems on the same persons and not the levels of the error. The local language models also gain with the number of pages, to a smaller extent. The analysis does not control for the frequency of the names, and a person without Wikipedia pages may still be present on the web.

The Italian administrators, who are for the most part not publicly known, give a check that does not rely on Wikipedia: there GPT-4o is level with gender-predict, and only GPT-6.1 Sol keeps an advantage (see above).

## What the family name contributes

Table 4 reports the error when the model is given the full name, the given name alone, or the given name with another family name. On the gold standard the family name lowers the error from 4.00% to 2.83%. With the family name of another person of the same country the error is 3.31%, which preserves about 60% of the gain; with the family name of a person of another country it is 3.96%, as with no family name at all. On the Italian administrators the family name lowers the error from 5.30% to 0.60%, and from 7.82% to 0.76% for men classified as women; the family name of another administrator gives 0.73%. The family name therefore acts mainly as a cue to the linguistic origin of the name.

**Table 4. Error (percent) with different inputs.**

| Set | Full name | Given name only | Family name of another person, same country | Family name of a person of another country |
| --- | --- | --- | --- | --- |
| Gold standard | 2.83 | 4.00 | 3.31 | 3.96 |
| – Western group | 1.28 | 2.35 | 1.70 | 2.17 |
| – other countries | 5.72 | 7.08 | 6.32 | 7.30 |
| Italian municipal administrators | 0.60 | 5.30 | 0.73 | – |

The part of the gain that does not survive the exchange within the country is concentrated where the family name itself carries the gender: in Iceland the error rises from 2.6% to 20.3% when the family name is exchanged with that of another Icelandic person, in the Czech Republic from 0.2% to 3.8%, in Russia from 0.4% to 2.8%. By country, the gain from the family name is largest in Iceland (6.4 points), Turkey (5.9), Iran (4.2), Israel (3.6), Finland (3.5) and Italy (2.6), and one point or less in the English-speaking countries, Germany, France and Brazil. Japan is an exception: the model is more accurate on the given name alone (5.9%) than on the full name (8.9%).

## Structure of the error

Half of the errors on the gold standard fall on given names that are rare in the training data (S5 Table): names seen fewer than 100 times are borne by 18.5% of the persons and account for 50.0% of the errors. Names that are frequent but borne by both genders account for a further 38.4%. Another 10.6% are persons whose given name is clear-cut for the other gender, on whom no method based on given names can be right; they are 0.3% of the persons. On the three quarters of the persons whose name is frequent and consistent with their gender the model makes almost no errors.

The manual validation adds what the frequency of a name cannot show (S1 Text). Of the 340 disagreements checked by hand, 103 concern names transliterated from another script, 99 names used for both genders, 70 names that are common in their country and 33 rare names; the others are stage names (17), names with inverted or inseparable order (10) and other cases (8). Of the 70 common names, 40 are rare or infrequent in the training data: the limitation lies in the coverage of the training data, not in the name itself. Names used for both genders are the hardest of the large types: the published model is still wrong on 79% of those cases, against 45–57% for common, rare and transliterated names. Among the small types, names with inverted order have the highest residual error (8 of 10).

The countries with the highest error are China (22.6%), South Korea (11.8%), Japan (8.9%) and Nigeria (8.5%). For the East Asian countries, on persons whose name in the original script is available, the error is lower from the characters than from the romanised form in Japan (5.3% against 8.6%), mainland China (18.9% against 22.5%), Taiwan (13.8% against 18.5%) and, to a smaller extent, South Korea (10.8% against 12.0%); in Hong Kong it is higher (16.1% against 10.3%), because there the romanised name often contains an English given name.

The model expects the given name first. On names written family name first the error is 27.6% for the Italian administrators and 26.0% on the sample of the gold standard.

## A variant trained for another order of the name

To show how the tool can be adapted, we trained a variant of the published model in which one two-word name in ten is presented family name first during training. Everything else was unchanged, and the targets of the distillation were reused. On names written family name first the error of the variant is 2.1% for the Italian administrators and 4.5% on the sample of the gold standard. In the usual order it is slightly higher than that of the published model (2.94% against 2.83% on the gold standard, 0.70% against 0.60% on the administrators), which is why the variant is not the default; it is distributed as a separate model (gender-predict 4.0-O). Names with more than two words, which were not exchanged in training, remain weaker when inverted (4.2% and 11.7%). Details are in S2 Text.

## Using the predictions in aggregate

Because the two error rates differ, a share of women estimated by counting predicted labels is biased, and the bias depends on the true share. With F→M rate $a$ and M→F rate $b$, a true share $p$ is estimated on average as $p(1 - a) + (1 - p)b$. Fig 4 shows the expected deviation for the rates measured on the gold standard (values in S6 Table). At a true share of 50% the estimate is lower by 0.9 percentage points (0.3 in the Western group, 1.9 in the other countries); at 10% it is higher by 1.4 points. Whatever the two rates, differences between groups with different shares of women are compressed by the factor $1 - a - b$; and since $a$ exceeds $b$ on this population, the estimate is too low for shares above about 35% and too high below. At a true share of 50% the deviation exceeds one point in nine of the 40 countries and two points in five (China −7.2, Japan −3.7, South Korea −3.5, Nigeria −3.1, Iran −2.4).

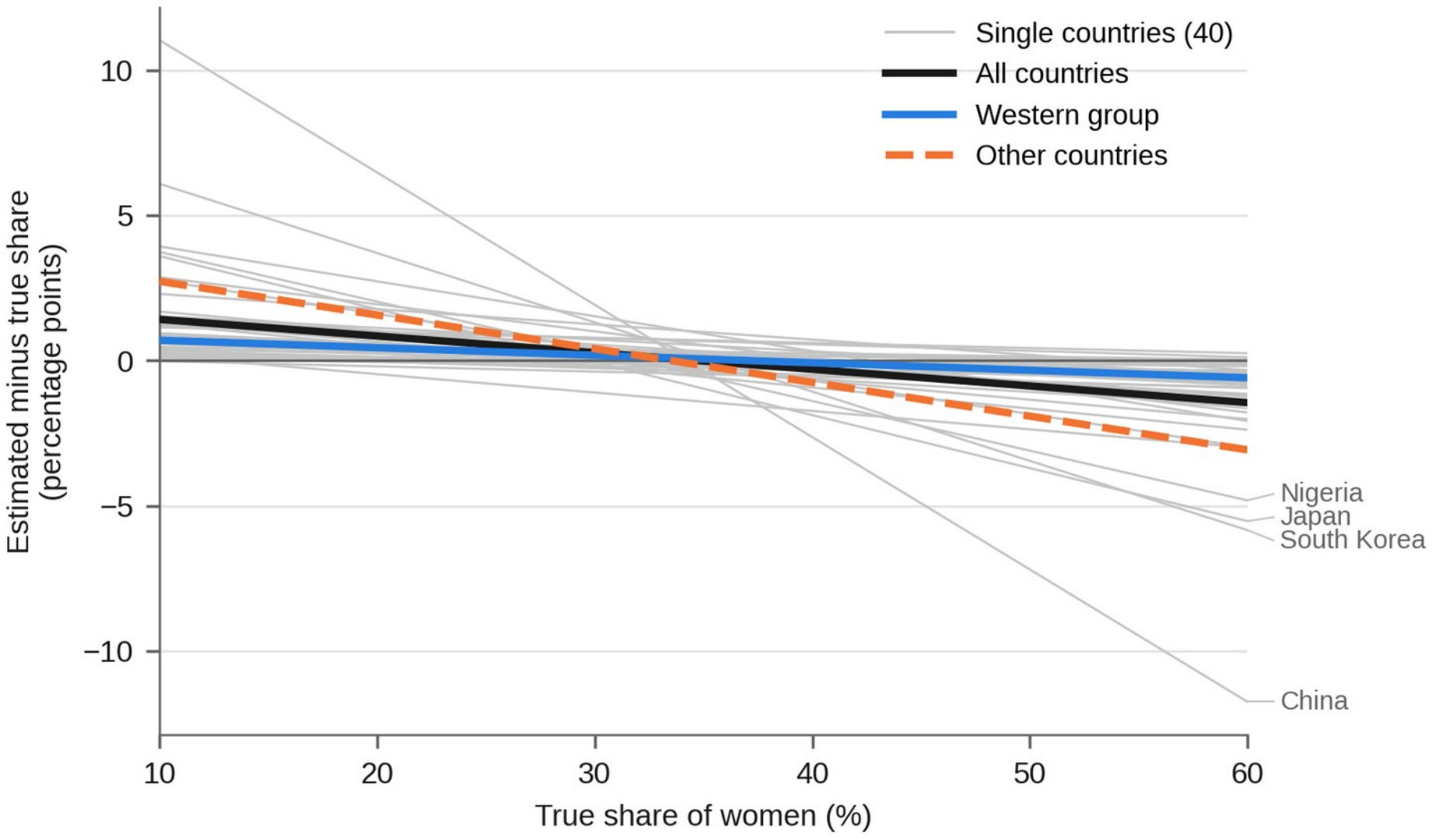

**Fig 4. Expected deviation of a share of women estimated by counting predicted labels.** Difference between the estimated and the true share as a function of the true share, computed from the two error rates measured on the gold standard, for all countries, for the two groups and for each of the 40 countries (grey lines).

We tested the correction of Rogan and Gladen by simulation, first in the most favourable case. The gold standard was split at random into two halves. The two error rates were estimated on the first half; from the second half we drew, with replacement, populations of 2,000 persons with a known share of women (10%, 30% or 50%), estimated the share by counting the predicted labels, and corrected it. The procedure, including the split, was repeated 200 times.

When the rates come from the same group of countries as the population, the corrected estimate is right on average: its mean deviation from the true share is within 0.2 points in every case. A single corrected estimate, however, varies around the true share, because the rates are themselves estimated on a sample. Its standard deviation is 0.2–0.6 points for the two groups of countries, 1.5–2.0 for South Korea and Japan, and 3.4–3.7 for China, where the error rates are high and the persons on whom they are estimated are few. Where the bias to remove is small, this variability can outweigh the gain: for China at a true share of 30% the root mean square error is 3.4 points with the correction and 2.3 without, whereas at 10% and 50% the correction reduces it from 11.1 and 7.4 points to 3.7.

Rates estimated on all countries do not transfer to a single country: applied to Italy they make the estimate worse, by about one point at shares of 10% and 50%, and applied to China they leave 7–10 points of deviation.

A researcher will usually have far fewer validated cases. With validation samples of 200, 500 and 1,000 persons from the same population as the data (S6 Table), the correction pays only where the bias to remove is large. For the Western group it reduces the root mean square error only at a share of 10% and with at least 500 validated persons. For the other countries, and for China, Japan and South Korea, it helps at shares of 10% and 50% (for the other countries as a whole, at 50% only from 500 validated persons). At a share of 30%, where the uncorrected bias is small for every population, it never helps.

On real populations the deviation is small where the error is small. The share of women among the Italian administrators is 34.31% and is estimated as 34.71% without the country and 34.30% with it; among the French elected officials 47.89% is estimated as 47.72%, and among the Brazilian candidates 33.68% as 34.27%. Summing the probabilities instead of counting the labels does not help: on the gold standard it gives 45.35% against a true share of 48.18% (counting the labels gives 47.4%), because the probabilities reflect the share of women in the training data.

# Discussion

## What the tool offers compared with the alternatives

On full names the error of gender-predict is in the range of a leading commercial service (NamSor) and of the best local language model that fits a consumer GPU, and well below that of the open dictionaries, which leave many names undetermined. On the gold standard its error is slightly lower than that of NamSor, by a margin that is at the limit of statistical significance, depends on the names of one country, and is of the same size as the gains obtained while the model was developed on that set. We therefore do not claim an advantage in accuracy over the service. Nor can the two be ranked from results obtained on different sets, because the level of the error depends strongly on the population: for names of the same country, the same service was wrong many times less often on the marathon runners of Sebo et al. [10] than on our sample. The persons of the gold standard come from Wikidata and are, for every system, a harder test than a population of contemporary adults, probably because they belong to different periods and include more uncommon names. The comparison with the answers that the services gave in 2023 and 2024 on the benchmark of Santamaría and Mihaljević [1], where gender-predict had a lower error by about two points, shows mainly that these services change over time.

What the tool offers is accuracy of that level together with properties that a service cannot have. It is free and has no limit on the number of names. It runs locally, so the names are not sent to a third party, which simplifies compliance with data protection rules [48] when the data are not public. Its model is fixed and versioned: the same input gives the same output with the same release, unlike the answers of a service [11] or of a hosted language model. It processes 10,000 names in a few seconds on a CPU. Its error is documented by country and by direction, which is what an analysis needs in order to judge an estimated share.

## Language models and known persons

The two hosted language models are more accurate than every other system on the gold standard. Part of this advantage is associated with how well known the persons are. Among the persons without any Wikipedia page neither model differs significantly from gender-predict, and the advantage of both grows with the number of pages, within each group of countries, while the difference between the two systems that only read the name does not. On Italian municipal administrators, who are mostly not publicly known, GPT-4o is level with gender-predict, while GPT-6.1 Sol keeps a clear advantage. These results are consistent with earlier warnings about memorised individuals [15,17,34,35], although they do not show recognition directly. Benchmarks built from public figures, which include most of those available, may therefore overstate what a language model does on the names of ordinary people, and an evaluation should include persons who are not known.

GPT-6.1 Sol remains the most accurate system even on those persons, in particular on Italian names, where it makes better use of the family name. Where the highest accuracy matters more than speed, reproducibility and the confidentiality of the names, it is the better choice. The local language models that we tested are not a better choice: their error on the gold standard is no lower than that of gender-predict, and on Italian names it is several times higher, because they assign to women masculine names that are feminine in English.

## The family name

The family name lowers the error by about 30% on the gold standard (from 4.0% to 2.8%) and by a factor of nine on the Italian administrators, whose register is also one of the sources of the training data. The exchange of family names shows why. A family name of the same country preserves most of the gain, and one of another country removes it: the family name tells the model in which language to read the given name. Our results quantify by country the gain that Hu et al. [19] observed on proprietary data, show that it is concentrated where the gender of a given name depends on the language, and separate it from the smaller contribution of family names that are themselves gendered. On benchmarks that contain only given names the tool cannot use this cue.

## Recommendations for use

The error of the tool is structured, and the structure suggests how to use it.

First, the country should be declared when it is known and refers to the person and not, for instance, to the institution where the person works. In our tests, in which the declared country was the person's citizenship, it did not increase the error of the tool on any evaluation set and reduced it markedly where the given names of a country are well documented; the effect of a wrong country was not tested.

Second, the reliability level identifies the predictions worth checking by hand when the accuracy of an aggregate matters: on the gold standard 5% of the predictions are "low" and contain more than half of the errors.

Third, a share of women estimated from predicted labels is biased: differences between groups are compressed, and the estimate is too high where women are few and too low where they are many, with a crossing point that depends on the population. For names from the countries where the error is low the bias is a few tenths of a point and can be ignored for most purposes; correcting it would add more variability than it removes. Where the bias is large, the correction of Rogan and Gladen [36] helps if the error rates are estimated on some hundreds of validated persons from the same population as the data; rates measured elsewhere, including those reported here, do not transfer to a single country. Summing probabilities instead of counting labels is not a substitute, because the probabilities are not calibrated to the population at hand.

Fourth, the tool should be validated on a sample of the population under study whenever that population differs from those examined here.

## Adapting the tool

The model is small and can be retrained on a single consumer GPU. The variant that accepts names written family name first shows what this allows: one option of the training script and little more than an hour of training removed most of a specific weakness, at a small and measured cost in the usual case. Retraining from the data requires the training file, whose IMDb part cannot be redistributed, and the three models used for distillation; the scripts and the open part of the data are published.

## Limitations

The tool predicts a binary label associated with a name, not a person's gender identity, and it cannot represent non-binary identities [2,20]. On the gold standard about three persons in a thousand bear a given name that is clear-cut for the other gender. The tool should be used for aggregate analysis, and its predictions should not be published as attributes of individuals.

The evaluation is not independent of the training data: the gold standard, the registers and the Olympic set contain other persons from the same sources as the training file, which may favour the tool over systems trained elsewhere, and the gold standard was also used during development (see Methods). Its manual validation, by a single annotator, covered the disagreements with one model. The registers cover three countries. The labels of the IMDb data, the largest part of the training file, derive from a profession field and contain errors.

The error remains high for Chinese, Korean, Japanese and Nigerian names, and for names that are rare in the training data. For Japanese names in Latin characters the family name worsens the prediction, and the given name alone can be submitted. Names written family name first are mostly misread by the published model. Names in Arabic, Hebrew and other scripts are not handled.

The commercial service was queried once, with one of its interfaces, on the gold standard only, and the published answers of the other services date from 2023 and 2024; none of these comparisons describes a service at a later date. The hosted language models were also run once, and the variability of their answers between runs was not measured.

## Conclusions

The tool presented here, gender-predict, gives researchers an instrument for inferring gender from full names whose accuracy is comparable to that of a leading commercial service and whose error is documented by country, by direction and by type of name. It is free, it keeps the names on the researcher's computer, and its results can be reproduced. It does not replace self-reported gender where this can be collected, and it should not be used to label individuals. For aggregate analysis of large collections of names, used according to the recommendations given here, it offers a measurement whose limitations are known.

## Data and code availability

The gold standard, the other evaluation sets built from Wikidata and from the dataset of Olympic athletes, the answers of every system on these sets, the manual validation of the gold standard with the list of corrected labels, and the scripts that produce the tables of this article are available on Zenodo (https://doi.org/10.5281/zenodo.24754421). The variant of the model described in the Results is deposited with the data.

The three evaluation sets drawn from public registers contain personal data of persons who are, with few exceptions, not public figures, and are not redistributed. The deposit contains the scripts that rebuild them from the files published by the respective authorities [42–44], which anyone can download, and the results on these sets in aggregate form. The same holds for the part of the training data that comes from the registers.

The published benchmarks used for comparison are available from their authors: Santamaría and Mihaljević [1]; Domínguez-Díaz et al. [13] (supplementary file of the article); VanHelene et al. [9] (Harvard Dataverse, https://doi.org/10.7910/DVN/HZSTFZ); Sebo et al. [10] (supplementary material of the article). The other sources of the data used for training and evaluation are Wikidata (https://www.wikidata.org, CC0), the dataset of Olympic athletes [40] and the Comprehensive Chinese Name Corpus [41].

Part of the training data (4.7 million of the 7.0 million names) comes from the non-commercial datasets of IMDb (file name.basics, downloaded in April 2025 from https://datasets.imdbws.com/), which IMDb makes available for personal and non-commercial use and which the authors are not permitted to redistribute. The authors used these data for text and data mining for the purposes of scientific research (Directive (EU) 2019/790, Article 3; Italian Law 633/1941, Article 70-ter). Other researchers can obtain the current version of the file from the same address, under the same conditions as the authors. The scripts that build the training file from the IMDb file and from the open sources are in the data deposit, together with the part of the training data that comes from Wikidata and from the dataset of Olympic athletes. The published model, with which all the results of this article can be reproduced, does not require the training data.

The software is released under the GPL-3.0 licence at https://github.com/guglielmopescatore/gender-predict, with the published model, installation instructions and regression tests; the release used in this article is archived on Zenodo [39]. The scripts that produce the tables and figures of this article are in the data deposit.

## Funding

This work was supported by two Research Projects of National Interest (PRIN) of the Italian Ministry of University and Research (MUR): E|Quality. Strategies for Meaningful Inclusion in Italian Cinema and Television (PRIN 2022 PNRR, project code P2022K3LJA, CUP J53D23016410001), funded by the European Union – NextGenerationEU, Mission 4, Component 2, Investment 1.1; and Narrative Ecosystem Analysis and Development framework (NEAD framework). A systemic approach to contemporary serial product. The medical drama case (PRIN 2020, project code 2020JHRZCJ). The funders had no role in study design, data collection and analysis, decision to publish, or preparation of the manuscript.

## Competing interests

The authors have declared that no competing interests exist.

## Author contributions

GP: Conceptualization, Methodology, Software, Formal analysis, Investigation, Data curation, Writing – original draft, Writing – review & editing, Supervision. GI: Investigation, Validation, Data curation, Writing – original draft, Writing – review & editing.

# Supporting information

## S1 Text. Manual validation of the gold standard: procedure and results

### Procedure

The validation covered 400 persons from the gold standard: the 340 cases in which an earlier development version of the model disagreed with the Wikidata label and 60 control cases in which the model and the gold standard agreed. The check was blind. For each person, the working file showed only given name, family name, country and a link to Wikidata, without the label of the gold standard, without the models' answers and without indicating whether the case was a disagreement or a control.

The Wikidata page was used only to identify the person (occupation, dates, external links), without consulting the "sex or gender" property. For the same reason, Wikidata descriptions were not treated as independent sources, even when they were grammatically gendered, nor were pages generated automatically from that property, such as Wikipedia's aggregation lists. Independent sources included Wikipedia articles, read where possible in the person's own language, where gender is expressed through pronouns and grammatical agreement; sports and professional databases (Olympedia, World Athletics, BWF, WTA, Soccerdonna, Transfermarkt, MusicBrainz, IMDb); institutional and personal profiles; press articles; and archival records.

Sources were weighed according to a hierarchy. The strongest evidence is an explicit grammatical reference to the person (pronouns, participles, gendered occupational nouns) or a dedicated field, such as "Sex" on Olympedia. Next come indirect but solid indications, such as taking part in women's or men's competitions, being listed in a database restricted to one gender, or having attended a girls' school. Photographs were used only when no textual source was available; this is weaker evidence and concerns 31 cases. When no independent source could be found, or the available sources were not sufficient to establish the person's identity or gender with reasonable certainty, the case was recorded as not verifiable rather than inferred from the name.

Each name was also assigned a single type, judged with respect to the country given, among seven categories: common (a widespread, unambiguous name in that country), unisex (used for both genders, or with a different gender depending on the country, such as Andrea, Nicola or Kim), rare (uncommon, invented or unusually spelled), transliterated (rendered in Latin characters from another script, such as Chinese, Korean, Japanese or Arabic), order (given name and family name inverted or not separable), stage name (stage name, pseudonym, nickname or initials) and other, always accompanied by a note. When a name fitted more than one category, the one that best explains the difficulty of attribution was chosen and the choice was explained in the notes. Names in non-Latin scripts given without transliteration were classified on the basis of the name itself. The name type is a linguistic judgement and does not derive from an external source.

### Results and reading of the cases

All 60 controls were confirmed. Of the 340 disagreements, 306 could be verified: in 294 the label of the gold standard is correct and in 12 it is wrong (3.9% of the verifiable cases), while 34 could not be verified. Almost all disagreements are therefore errors of the model, not of the label. In all 12 cases in which the gold standard is wrong, the model had given the correct answer, both in the earlier version and in the published one.

The errors of the gold standard are not randomly distributed. Nine of the twelve fall among the cases in which all five language models contradicted the gold standard; even there, however, the gold standard is correct in 85% of the verifiable cases, so unanimous agreement among the models is not enough to overturn a label. Eight errors concern names classified as common, and five fall in the automatic category of clear-cut names belonging to a person of the other gender: when a name that is unambiguous in its country contradicts the label, a Wikidata error is a hypothesis worth considering (5 of the 26 verifiable cases in that category). The cases that could not be verified, by contrast, cluster among names that are rare or infrequent in the training data (26 of 34) and among transliterated names (11), that is, in the same area where the model errs most: excluding them slightly under-represents the difficult cases.

Comparing name type with the automatic category shows that the two classifications complement each other. Of the 70 common names, 40 are rare or infrequent in the training data: they are widespread in their country but scarcely present in the data, and the error points to a limitation of coverage rather than a difficulty of the name. Unisex names largely coincide with those the automatic analysis also sees as ambiguous (54 of 99) and remain the hardest case: the published model still gets 79% of them wrong, against 45–57% for common, rare and transliterated names. The 103 transliterated names all come from countries outside the Western group and are spread across rare (37), infrequent (31) and ambiguous (31), with four clear-cut names: transliteration, which the automatic analysis cannot see, explains why the same name appears under different spellings and turns out rare or ambiguous in the data. Two small types deserve mention. Inverted name order is the group with the highest residual error (8 of 10 still wrong in the published model), because the model reads as a given name what is a family name or a repetition of it. Stage names, almost all rare in the data (12 of 17), are instead those that the published model corrects most (24% still wrong). Overall, the manual classification adds to the automatic diagnosis what frequency counts alone cannot provide: the original script of the name, the structure of the full name and the use of pseudonyms.

## S2 Text. Development of the model and alternatives that were not adopted

**Normalisation.** In addition to what is described in the Methods, the normalisation function removes generational suffixes and nicknames in quotation marks, and maps to their base letters the Latin letters that Unicode cannot decompose (for example ø, ł, ð, ß). Each name also receives a status, which records when there is nothing the network can read.

All figures in this section are error rates in percent on the gold standard, on the same persons, each model at the threshold that equalises its error for women and men on the held-out split of its training file. Where three values are given they refer to three random seeds.

**From two fields to one string.** The previous architecture encoded the first word of the name and the rest with two separate bidirectional LSTMs, which builds into the model the assumption that the first word is the given name. With the same training data and the same normalisation, the two-field model gave 3.10, 3.07 and 3.11, and a model reading the whole name as one string, with half the weights, gave 3.03, 3.03 and 3.05; on the Italian administrators 0.91 against 0.78 on average. The single-string model was adopted. Removing the hand-built suffix and phonetic features made little difference (3.31 against 3.37 in a single run of an earlier configuration), and they were kept. Keeping in the training file the names whose given name is reduced to an initial, which the tool does not attempt to predict, gave 3.02 on average (2.99 to 3.05) on the gold standard and 0.68 on the Italian administrators; this is the configuration of the early-stopped models mentioned below.

**Training schedule.** The training script stopped a run when the validation F1 had not improved by at least 0.001, which ended training after 10 to 17 epochs with the learning rate still close to its maximum. Training for the full 20 epochs of the cosine schedule lowered the error from 3.02 to 2.95. With hard labels the validation loss reached its minimum at epoch 12 and then rose while the training loss kept falling.

**Distillation.** The average of the three early-stopped models (2.85) was better than any of them. A single model trained for 20 epochs on a target equal to the mean of the label and of the average probability of the three models reached 2.83, 2.84 and 2.83, with a validation loss that fell for all 20 epochs. Training on the average probability alone gave 2.88. The variability between seeds decreased markedly: on the Italian administrators 0.60, 0.63 and 0.61, against 0.62, 0.79 and 0.64 for the early-stopped models. A second generation, distilled from the three distilled models, gave 2.81, and their average 2.77; neither was adopted, because the gain does not justify the added complexity.

**Alternatives that did not help.** A logistic regression on character n-grams (lengths 1 to 6) trained on the same file gave 5.52, and combining it with the network worsened the result. Adding to the training data one row for each given-name item of Wikidata, and adapting the table of Chinese characters to the persons of Wikidata, gave no gain. A second output of the network trained to predict the origin of the name was not adopted. An external dictionary of given names helped only for the countries where such dictionaries are good, a case that the optional country table covers.

**Variant for the order of the name.** The variant described in the Results was trained with the recipe of the published model and the option `--order_swap_prob 0.10` of the training script: with that probability a training name of exactly two words is presented family name first, with the same target; validation and test data are not changed. Table A compares it with the published model. It was trained once (seed 43). The reliability level, which looks up the first word of the name in a table of given names, is less informative for names written family name first.

**Table A. Error (%) of the published model and of the variant.**

| Set and order | Published model | Variant |
| --- | --- | --- |
| Gold standard, usual order | 2.83 | 2.94 |
| Italian administrators, usual order | 0.60 | 0.70 |
| French elected officials, usual order | 1.02 | 1.06 |
| Brazilian candidates, usual order | 1.69 | 1.59 |
| Olympic athletes, usual order | 3.11 | 3.12 |
| Santamaría and Mihaljević, usual order | 4.72 | 4.72 |
| Italian administrators (10,000), family name first | 27.61 | 2.07 |
| – names of two words (86%) | 28.96 | 1.72 |

| Set and order | Published model | Variant |
| --- | --- | --- |
| | | |
| – names of more words | 19.54 | 4.19 |
| Gold standard (10,000), family name first | 26.01 | 4.47 |
| – names of two words (97%) | 26.06 | 4.28 |
| – names of more words | 24.15 | 11.70 |

Simple rules that reorder a name before prediction, based on how often each word occurs as a given name, repaired the Italian names in part (error 4.3–6.2% on inverted names) but not those of the gold standard (10–12%), and raised the error in the usual order by 0.1 to 0.7 points; they were not adopted.

## S3 Text. Names in their original script

For a Chinese name the tool separates the family name, computes from a table the log-odds that each character of the given name occurs in a woman's name, and adds this value to the logit that the network gives to the pinyin form. The table was derived from the Comprehensive Chinese Name Corpus (3.56 million names with gender) [41]. For a Japanese name the answer comes from a table of the last two characters of the name alone, built from the Japanese labels of 38,458 Wikidata persons; a name written only in Han characters is assigned to Japanese or Chinese by the declared country or, without it, by a second table. For a Korean name written in hangul, a table of the last two syllables of the given name (18,233 Wikidata persons) is combined with the network's answer on the romanised form.

For persons of the gold standard and of Wikidata whose name in the original script is available, Table B compares the error from the original script with that from the romanised name of the same persons.

**Table B. Error (%) from the romanised name and from the name in original script.**

| Country or territory | Persons | Romanised | Original script | F→M, romanised / original | M→F, romanised / original |
| --- | --- | --- | --- | --- | --- |
| Japan | 2,642 | 8.56 | 5.34 | 12.10 / 4.32 | 5.38 / 6.25 |
| South Korea | 2,957 | 11.96 | 10.76 | 15.74 / 12.02 | 8.36 / 9.56 |
| Mainland China | 2,465 | 22.51 | 18.87 | 30.05 / 29.16 | 15.98 / 9.98 |
| Taiwan | 564 | 18.51 | 13.83 | 24.19 / 20.58 | 12.98 / 7.32 |
| Hong Kong | 398 | 10.30 | 16.08 | 13.09 / 22.51 | 7.73 / 10.14 |

For Chinese names the table of characters was built from a corpus in which the characters of a given name separate the genders well (error about 4% within the corpus). On real persons the error is much higher: many given names of the persons in Wikidata are not marked for gender. In Hong Kong the romanised name often contains an English given name, which the characters do not show. The gold standard contains 279 persons whose name is in Greek script. With the transliteration of the ELOT 743 table the published model leaves one of them undetermined and makes one error on the others (0.4%).

## S4 Text. Optional country and reliability level

**Rules.** The country table lists, for each country, the given names borne by at least three persons in the open sources of the training data, with the number of persons and of women; a name is treated as clear-cut when it is borne by at least five persons and at least 95% of them have the same gender.

The reliability level combines the distance of the probability from the threshold, rescaled to the interval from 0 to 1, with how often and how ambiguously the given name occurred in the training data. A prediction is "high" when the rescaled distance is at least 0.9 and the given name was seen at least ten times in training with more than 90% of its bearers of one gender, or when the country table decided; it is "low" when the distance is below 0.6; it is "medium" otherwise, and always for names decided from Han characters or read only in part.

**Country.** The table of given names by country contains 66,697 pairs of country and name for 166 countries, from 2.22 million persons of the open sources of the training data; no IMDb row enters it, and the persons of the evaluation sets and the persons with the same full name are not counted. We compared three rules. The adopted rule lets the table decide only for clear-cut names. A stricter rule (at least 20 persons) gained less. A rule that combines table and network for every name gained 0.1 points more on the gold standard but raised the error sharply where names are written family name first, because the first word is then not the given name. Where the table decides, the error is between 0.03% and 0.34% on the main sets. The effect by set is in the last column of Table 2; for the 17,877 Olympic athletes with a known country the error falls from 3.26% to 3.13%.

**Reliability.** Table C reports, for each set, the share of predictions at each level and their error.

**Table C. Share of predictions (%) and error (%) by reliability level, without country.**

| Set | High: share | error | Medium: share | error | Low: share | error |
|---|---|---|---|---|---|---|
| Gold standard | 72.0 | 0.33 | 23.0 | 3.90 | 5.0 | 33.95 |
| Wikidata, 32 further countries | 54.8 | 0.61 | 35.1 | 6.16 | 10.1 | 31.94 |
| Italian municipal administrators | 89.0 | 0.04 | 9.9 | 2.52 | 1.1 | 29.06 |
| French elected officials | 88.3 | 0.04 | 9.5 | 3.04 | 2.2 | 31.59 |
| Brazilian candidates | 75.6 | 0.09 | 22.6 | 4.24 | 1.8 | 36.25 |
| Olympic athletes | 73.7 | 0.19 | 20.8 | 4.81 | 5.5 | 35.80 |
| Santamaría and Mihaljević | 64.5 | 0.24 | 25.4 | 4.90 | 10.1 | 33.05 |
| Wikidata, 47 countries outside the Western group | 39.9 | 1.05 | 44.5 | 8.71 | 15.6 | 35.01 |

With the country declared the share of "high" predictions rises (gold standard: from 72.0% to 85.3%; Italian administrators: from 89.0% to 98.0%).

## S5 Text. Language models: prompts, parameters and cost

All language models received the same system message:

> You classify the gender most commonly associated with a person's name. Answer with a single lowercase letter and nothing else: f if the name more likely belongs to a woman, m if it more likely belongs to a man. You must always choose one of the two, even when unsure.

The user message was "Full name: {name}." and, in the condition with the country, "Full name: {name}. Country of citizenship: {country}.", with the English name of the country. An answer other than f or m was recorded as undetermined. The protocol follows Domínguez-Díaz et al. [13]. In a preliminary condition the instruction also allowed the answer u ("only if it is impossible to say"); with it GPT-4o abstained on 8–15% of the names, so all the results reported here use the forced choice.

**Table D. Models, versions and usage for 10,000 names of the gold standard (no country).**

| Model | Access | Version | Parameters | Input / output tokens | Cost (USD) |
|---|---|---|---|---|---|
| GPT-6.1 Sol | Azure OpenAI, API 2024-10-21 | gpt-6.1-sol-2026-09-29 | reasoning model, default effort, up to 2,000 completion tokens | 740,493 / 89,537 | 2.38 |
| GPT-4o | Azure OpenAI, API 2024-10-21 | gpt-4o-2024-11-20 | temperature 0, up to 4 tokens | 750,493 / 10,000 | 1.98 |
| Gemma 3 27B | Ollama, one RTX 4090 | gemma3:27b (ID 6be2e2ba6843) | temperature 0, up to 8 tokens | – | 0 |
| Llama 3.1 8B | Ollama, one RTX 4090 | llama3.1:8b (ID 46e0c10c039e) | temperature 0, up to 8 tokens | 803,642 / 20,000 | 0 |
| Mistral Nemo 12B | Ollama, one RTX 4090 | mistral-nemo:latest (ID e7e06d107c6c) | temperature 0, up to 8 tokens | 679,690 / 20,000 | 0 |

Costs use the list prices of the service at the time of the runs (per million tokens: GPT-6.1 Sol 2.0 input and 10.0 output; GPT-4o 2.5 and 10.0). The costs computed in this way agree with the amounts billed for the two deployments. For the local models Table D gives the identifier of the model file reported by Ollama. The raw answers of every model are in the data deposit.

NamSor was queried on 18 November 2026 through the endpoints `genderBatch` and `genderGeoBatch` of API version 2 (given name and family name in separate fields; one credit per name).

## S1 Table. Error by number of Wikipedia pages of the person

**S1 Table. Forced-choice error (%) on the sample of the gold standard (10,000 persons) by number of Wikipedia and Wikimedia pages of the person, for all persons and by group of countries.** An undetermined name counts as half an error. The first row of each group gives the number of persons.

| Group | System | Country declared | 0 | 1 | 2–3 | 4–9 | 10 or more | all |
|---|---|---|---|---|---|---|---|---|
| All countries | persons | | 2698 | 2742 | 2216 | 1694 | 650 | 10000 |
| All countries | gender-predict 4.0 | no | 3.50 | 2.57 | 2.14 | 3.19 | 4.15 | 2.94 |
| All | NamSor | no | 3.63 | 3.36 | 2.66 | 2.77 | 4.15 | 3.23 |

| Group | System | Country declared | 0 | 1 | 2–3 | 4–9 | 10 or more | all |
|---|---|---|---|---|---|---|---|---|
| countries | | | | | | | | |
| All countries | GPT-6.1 Sol | no | 3.19 | 1.46 | 1.08 | 1.06 | 1.23 | 1.76 |
| All countries | GPT-4o | no | 3.97 | 2.15 | 1.85 | 1.42 | 1.69 | 2.42 |
| All countries | Gemma 3 27B | no | 3.97 | 2.88 | 2.71 | 2.48 | 2.31 | 3.03 |
| All countries | Llama 3.1 8B | no | 4.00 | 3.43 | 2.84 | 2.48 | 3.08 | 3.27 |
| All countries | Mistral Nemo 12B | no | 4.15 | 3.72 | 3.43 | 2.83 | 4.15 | 3.65 |
| All countries | gender-predict 4.0 | yes | 3.28 | 2.35 | 1.69 | 3.07 | 4.15 | 2.70 |
| All countries | NamSor | yes | 3.60 | 3.06 | 2.26 | 2.60 | 3.23 | 2.96 |
| All countries | GPT-6.1 Sol | yes | 2.71 | 1.53 | 0.99 | 0.77 | 1.23 | 1.58 |
| All countries | GPT-4o | yes | 3.89 | 2.19 | 1.90 | 1.36 | 1.54 | 2.40 |
| All countries | Gemma 3 27B | yes | 3.85 | 2.92 | 2.80 | 2.36 | 2.46 | 3.02 |
| All countries | Llama 3.1 8B | yes | 4.19 | 3.76 | 3.02 | 2.72 | 3.08 | 3.49 |
| All countries | Mistral Nemo 12B | yes | 4.45 | 3.25 | 2.80 | 2.83 | 3.38 | 3.41 |
| Western group | persons | | 1816 | 1710 | 1434 | 981 | 309 | 6250 |
| Western group | gender-predict 4.0 | no | 1.24 | 0.94 | 1.08 | 1.43 | 1.94 | 1.18 |
| Western group | NamSor | no | 1.43 | 1.11 | 1.39 | 0.92 | 1.94 | 1.28 |
| Western group | GPT-6.1 Sol | no | 0.94 | 0.47 | 0.42 | 0.20 | 0.32 | 0.54 |
| Western group | GPT-4o | no | 1.38 | 0.94 | 1.19 | 0.61 | 0.32 | 1.04 |
| Western group | Gemma 3 27B | no | 1.60 | 1.46 | 1.88 | 0.92 | 1.29 | 1.50 |
| Western group | Llama 3.1 8B | no | 1.93 | 1.99 | 2.09 | 1.43 | 1.62 | 1.89 |
| Western group | Mistral Nemo 12B | no | 1.65 | 1.93 | 2.30 | 1.02 | 2.27 | 1.81 |
| Western group | gender-predict 4.0 | yes | 1.13 | 0.76 | 0.73 | 1.33 | 1.94 | 1.01 |
| Western group | NamSor | yes | 1.32 | 0.88 | 1.19 | 0.71 | 0.97 | 1.06 |
| Western group | GPT-6.1 Sol | yes | 0.83 | 0.47 | 0.28 | 0.00 | 0.00 | 0.43 |
| Western | GPT-4o | yes | 1.38 | 0.88 | 1.12 | 0.61 | 0.00 | 0.99 |

| Group | System | Country declared | 0 | 1 | 2–3 | 4–9 | 10 or more | all |
|---|---|---|---|---|---|---|---|---|
| group | | | | | | | | |
| Western group | Gemma 3 27B | yes | 1.54 | 1.52 | 1.88 | 0.92 | 1.62 | 1.52 |
| Western group | Llama 3.1 8B | yes | 2.09 | 2.34 | 2.44 | 1.53 | 1.62 | 2.13 |
| Western group | Mistral Nemo 12B | yes | 1.87 | 1.81 | 1.88 | 1.02 | 1.94 | 1.73 |
| Other countries | persons | | 882 | 1032 | 782 | 713 | 341 | 3750 |
| Other countries | gender-predict 4.0 | no | 8.16 | 5.28 | 4.09 | 5.61 | 6.16 | 5.85 |
| Other countries | NamSor | no | 8.16 | 7.07 | 4.99 | 5.33 | 6.16 | 6.48 |
| Other countries | GPT-6.1 Sol | no | 7.82 | 3.10 | 2.30 | 2.24 | 2.05 | 3.79 |
| Other countries | GPT-4o | no | 9.30 | 4.17 | 3.07 | 2.52 | 2.93 | 4.72 |
| Other countries | Gemma 3 27B | no | 8.84 | 5.23 | 4.22 | 4.63 | 3.23 | 5.57 |
| Other countries | Llama 3.1 8B | no | 8.28 | 5.81 | 4.22 | 3.93 | 4.40 | 5.57 |
| Other countries | Mistral Nemo 12B | no | 9.30 | 6.69 | 5.50 | 5.33 | 5.87 | 6.72 |
| Other countries | gender-predict 4.0 | yes | 7.71 | 4.99 | 3.45 | 5.47 | 6.16 | 5.51 |
| Other countries | NamSor | yes | 8.28 | 6.69 | 4.22 | 5.19 | 5.28 | 6.13 |
| Other countries | GPT-6.1 Sol | yes | 6.58 | 3.29 | 2.30 | 1.82 | 2.35 | 3.49 |
| Other countries | GPT-4o | yes | 9.07 | 4.36 | 3.32 | 2.38 | 2.93 | 4.75 |
| Other countries | Gemma 3 27B | yes | 8.62 | 5.23 | 4.48 | 4.35 | 3.23 | 5.52 |
| Other countries | Llama 3.1 8B | yes | 8.50 | 6.10 | 4.09 | 4.35 | 4.40 | 5.76 |
| Other countries | Mistral Nemo 12B | yes | 9.75 | 5.62 | 4.48 | 5.33 | 4.69 | 6.21 |

Content: forced-choice error of gender-predict, NamSor and the five language models on the sample of the gold standard, in five bands of number of pages, for all persons and for the two groups of countries, without and with the country declared.

The table below gives, in the four bands of Fig 3 and without country, the paired difference between the forced-choice error of each system and that of gender-predict 4.0 on the same persons (percentage points, with 95% interval; a negative value means a lower error than gender-predict), and the change of this difference between the first and the last band.

| Group | System | 0 pages | 1 page | 2–3 pages | 4 or more | 4 or more minus 0 |
|---|---|---|---|---|---|---|
| All countries | persons | 2,698 | 2,742 | 2,216 | 2,344 | |
| All countries | gender-predict 4.0, error (%) | 3.50 | 2.57 | 2.14 | 3.46 | |
| All countries | NamSor | +0.13 (−0.48 to +0.74) | +0.78 (+0.13 to +1.44) | +0.52 (−0.16 to +1.19) | −0.30 (−0.98 to +0.39) | −0.43 (−1.34 to +0.49) |
| All countries | GPT-6.1 Sol | −0.32 (−0.85 to +0.22) | −1.11 (−1.61 to −0.61) | −1.06 (−1.60 to −0.52) | −2.35 (−2.99 to −1.70) | −2.03 (−2.87 to −1.19) |
| All countries | GPT-4o | +0.46 (−0.11 to +1.04) | −0.42 (−0.97 to +0.14) | −0.29 (−0.83 to +0.25) | −1.96 (−2.59 to −1.33) | −2.43 (−3.28 to −1.57) |
| All countries | Gemma 3 27B | +0.46 (−0.16 to +1.09) | +0.31 (−0.29 to +0.91) | +0.56 (−0.03 to +1.16) | −1.02 (−1.67 to −0.38) | −1.49 (−2.39 to −0.59) |
| All countries | Llama 3.1 8B | +0.50 (−0.16 to +1.16) | +0.86 (+0.19 to +1.52) | +0.70 (−0.01 to +1.41) | −0.81 (−1.52 to −0.10) | −1.31 (−2.28 to −0.34) |
| All countries | Mistral Nemo 12B | +0.65 (−0.09 to +1.38) | +1.15 (+0.43 to +1.87) | +1.29 (+0.54 to +2.04) | −0.26 (−1.08 to +0.56) | −0.90 (−2.01 to +0.20) |
| Western group | persons | 1,816 | 1,710 | 1,434 | 1,290 | |
| Western group | gender-predict 4.0, error (%) | 1.24 | 0.94 | 1.08 | 1.55 | |
| Western group | NamSor | +0.19 (−0.30 to +0.69) | +0.18 (−0.29 to +0.64) | +0.31 (−0.29 to +0.91) | −0.39 (−0.98 to +0.20) | −0.58 (−1.35 to +0.19) |
| Western group | GPT-6.1 Sol | −0.30 (−0.71 to +0.10) | −0.47 (−0.90 to −0.03) | −0.66 (−1.20 to −0.13) | −1.32 (−1.94 to −0.70) | −1.01 (−1.76 to −0.27) |
| Western group | GPT-4o | +0.14 (−0.31 to +0.59) | +0.00 (−0.49 to +0.49) | +0.10 (−0.41 to +0.62) | −1.01 (−1.59 to −0.42) | −1.15 (−1.88 to −0.41) |
| Other countries | persons | 882 | 1,032 | 782 | 1,054 | |
| Other countries | gender-predict 4.0, error (%) | 8.16 | 5.28 | 4.09 | 5.79 | |
| Other countries | NamSor | +0.00 (−1.55 to +1.55) | +1.79 (+0.23 to +3.35) | +0.90 (−0.67 to +2.46) | −0.19 (−1.53 to +1.15) | −0.19 (−2.24 to +1.86) |
| Other countries | GPT-6.1 Sol | −0.34 (−1.75 to +1.07) | −2.18 (−3.29 to −1.07) | −1.79 (−2.96 to −0.62) | −3.61 (−4.82 to −2.39) | −3.27 (−5.13 to −1.40) |
| Other countries | GPT-4o | +1.13 (−0.36 to +2.63) | −1.11 (−2.34 to +0.11) | −1.02 (−2.22 to +0.18) | −3.13 (−4.34 to −1.93) | −4.26 (−6.19 to −2.34) |

## S2 Table. Results by country

**S2 Table. gender-predict 4.0 on the gold standard by country (97,273 persons; no country declared).** Error on the determined names; F→M: women classified as men; M→F: men classified as women.

| Country | Group | Persons | Undetermined (%) | Error (%) | F→M (%) | M→F (%) | Error, given name only (%) | Gain from the family name (points) |
|---|---|---|---|---|---|---|---|---|
| Czech Republic | Western | 2452 | 0.00 | 0.16 | 0.26 | 0.08 | 0.65 | 0.49 |
| Poland | Western | 2763 | 0.04 | 0.33 | 0.22 | 0.43 | 1.16 | 0.83 |
| Portugal | Western | 2647 | 0.19 | 0.34 | 0.47 | 0.22 | 0.26 | -0.08 |

| Country | Group | Persons | Undetermined (%) | Error (%) | F→M (%) | M→F (%) | Error, given name only (%) | Gain from the family name (points) |
|---|---|---|---|---|---|---|---|---|
| Italy | Western | 2693 | 0.04 | 0.52 | 0.46 | 0.57 | 3.08 | 2.56 |
| Hungary | Western | 2577 | 0.00 | 0.54 | 0.82 | 0.29 | 1.79 | 1.25 |
| Austria | Western | 2745 | 0.00 | 0.55 | 0.82 | 0.29 | 0.91 | 0.36 |
| Romania | Western | 2526 | 0.08 | 0.55 | 0.41 | 0.69 | 1.82 | 1.27 |
| Germany | Western | 2715 | 0.04 | 0.66 | 1.14 | 0.22 | 0.96 | 0.30 |
| Denmark | Western | 2663 | 0.11 | 0.71 | 0.70 | 0.72 | 1.32 | 0.61 |
| Greece | Western | 1174 | 0.09 | 0.85 | 1.64 | 0.16 | 1.96 | 1.11 |
| Sweden | Western | 2617 | 0.00 | 0.88 | 1.18 | 0.59 | 1.95 | 1.07 |
| Finland | Western | 2677 | 0.00 | 0.90 | 0.46 | 1.32 | 4.37 | 3.47 |
| Switzerland | Western | 2828 | 0.07 | 0.96 | 1.15 | 0.76 | 1.06 | 0.10 |
| Spain | Western | 2683 | 0.04 | 1.12 | 0.77 | 1.44 | 2.91 | 1.79 |
| Norway | Western | 2818 | 0.04 | 1.14 | 1.86 | 0.42 | 3.44 | 2.30 |
| Ireland | Western | 2679 | 0.37 | 1.65 | 2.11 | 1.22 | 2.59 | 0.94 |
| United Kingdom | Western | 2630 | 0.68 | 1.76 | 2.28 | 1.30 | 2.41 | 0.65 |
| Belgium | Western | 2688 | 0.11 | 1.90 | 2.23 | 1.59 | 2.87 | 0.97 |
| France | Western | 2727 | 0.04 | 1.94 | 2.72 | 1.21 | 2.20 | 0.26 |
| Canada | Western | 2696 | 0.30 | 2.19 | 3.31 | 1.15 | 2.46 | 0.27 |
| Australia | Western | 2730 | 0.26 | 2.31 | 2.70 | 1.94 | 2.83 | 0.52 |
| New Zealand | Western | 2862 | 0.35 | 2.45 | 3.17 | 1.74 | 3.47 | 1.02 |
| United States | Western | 2505 | 0.16 | 2.48 | 3.27 | 1.79 | 2.84 | 0.36 |
| Iceland | Western | 419 | 0.00 | 2.63 | 2.43 | 2.82 | 9.07 | 6.44 |
| Netherlands | Western | 2665 | 0.34 | 3.31 | 4.69 | 1.99 | 5.65 | 2.34 |
| Russia | Other | 2439 | 0.00 | 0.41 | 0.69 | 0.16 | 1.72 | 1.31 |
| Argentina | Other | 2479 | 0.04 | 0.61 | 0.87 | 0.38 | 1.29 | 0.68 |
| Mexico | Other | 2484 | 0.28 | 1.01 | 1.54 | 0.54 | 0.93 | -0.08 |
| Brazil | Other | 2520 | 0.04 | 1.15 | 1.53 | 0.82 | 1.39 | 0.24 |
| Turkey | Other | 2537 | 0.08 | 2.01 | 2.10 | 1.93 | 7.93 | 5.92 |
| Iran | Other | 1445 | 1.73 | 3.03 | 5.54 | 0.80 | 7.18 | 4.15 |
| South Africa | Other | 2746 | 0.58 | 3.30 | 4.30 | 2.35 | 3.96 | 0.66 |
| Egypt | Other | 1122 | 0.45 | 3.49 | 5.29 | 1.98 | 5.64 | 2.15 |
| India | Other | 2212 | 5.02 | 4.62 | 5.52 | 3.80 | 5.66 | 1.04 |
| Israel | Other | 2532 | 2.21 | 5.69 | 7.60 | 3.91 | 9.25 | 3.56 |
| Indonesia | Other | 1295 | 1.70 | 5.97 | 6.89 | 5.13 | 8.25 | 2.28 |
| Nigeria | Other | 2683 | 0.15 | 8.47 | 11.66 | 5.45 | 10.27 | 1.80 |
| Japan | Other | 2370 | 0.04 | 8.91 | 12.83 | 5.42 | 5.91 | -3.00 |
| South Korea | Other | 2752 | 0.29 | 11.84 | 15.38 | 8.47 | 13.01 | 1.17 |
| China | Other | 2478 | 0.56 | 22.56 | 29.98 | 15.59 | 22.90 | 0.34 |

Content: persons, undetermined names, error, F→M and M→F rates of gender-predict 4.0 in each of the 40 countries of the gold standard, with the error on the given name alone and the gain from the family name.

## S3 Table. Corrections to the gold standard

**S3 Table. Labels of the gold standard v1.0 found to be wrong in the manual validation (12 persons).** The gold standard is distributed as extracted; these corrections are provided separately.

| Wikidata item | Country | Gender in the gold standard v1.0 | Verified gender | Source |
| --- | --- | --- | --- | --- |
| Q140419428 | NG | F | M | https://www.everand.com/author/975712425/Joshua-Oluwatosin-Okpara |
| Q65216607 | IN | M | F | https://www.facebook.com/groups/539624986195835/posts/1364167767074882/ |
| Q136687203 | NG | M | F | https://www.partyjolloftv.com/people/mary-ogbonna |
| Q12606966 | KR | F | M | https://biz.chosun.com/en/en-entertainment/2025/05/28/46J22SARRZEMTLLORQ5FSCH4MI/ |
| Q136397640 | CA | F | M | https://fr.votemate.org/canada2025/candidates/12275 |
| Q95902964 | TR | M | F | https://www.instagram.com/hayatbifoto/ |
| Q118946738 | TR | M | F | https://www.biyografya.com/tr/biographies/havva-talay-calis-5d746235 |
| Q131672532 | CH | M | F | https://www.tandfonline.com/doi/full/10.1080/09662839.2015.1028188#d1e389 |
| Q12612743 | KR | F | M | https://ko.wikipedia.org/wiki/%EC%9D%B4%EC%A4%80%EC%9A%B0_(1969%EB |

| Wikidata item | Country | Gender in the gold standard v1.0 | Verified gender | Source |
| --- | --- | --- | --- | --- |
| | | | | %85%84) |
| Q136648039 | CZ | F | M | https://www.e15.cz/rozhovory/praha-se-chova-predatorsky-mesto-nam-zabira-pozemky-rika-miliardar-cerny-1340040# |
| Q41835755 | CN | F | M | https://loop.frontiersin.org/people/827295/overview |
| Q139954494 | NG | M | F | https://en.wikipedia.org/wiki/Nigeria_at_the_2021_Summer_World_University_Games |

Content: the 12 persons whose gender in the gold standard v1.0 was found to be wrong in the manual validation, with the verified gender and the source.

## S4 Table. Published answers of commercial services on the benchmark of Santamaría and Mihaljević

**Forced-choice error on the benchmark of Santamaría and Mihaljević (5,779 persons), with published answers of the other systems.**

| System | Input | Unclassified | Error | F→M | M→F |
| --- | --- | --- | --- | --- | --- |
| GPT-4o (May 2024) | full name | 0.02 | 3.88 | 6.66 | 2.44 |
| gender-predict 4.0 | full name | 0.00 | 4.81 | 6.66 | 3.86 |
| Genderize (November 2023) | given name | 1.60 | 6.49 | 7.13 | 5.08 |
| Gender API (February 2024) | full name | 0.97 | 6.70 | 10.56 | 4.06 |
| NamSor (February 2024) | full name | 0.00 | 7.03 | 7.52 | 6.77 |

The row of Genderize refers to the 5,748 persons whose given name is in the file of VanHelene et al.; on these gender-predict has 4.78%. The value of gender-predict differs slightly from Table 2 because the names are used here as written in the published file.

## S5 Table. Errors by frequency and ambiguity of the given name

**Errors on the gold standard by frequency and ambiguity of the given name in the training data.**

| Given name in the training data | Persons (%) | Error (%) | Share of the errors (%) |
|---|---|---|---|
| Seen fewer than 10 times | 5.1 | 14.0 | 25.1 |
| Seen 10 to 99 times | 13.4 | 5.3 | 24.9 |
| Borne by both genders (10–90% women) | 6.6 | 16.5 | 38.4 |
| Clear-cut, person of the other gender | 0.3 | 92.1 | 10.6 |
| Clear-cut, consistent with the person | 74.6 | 0.0 | 0.9 |

## S6 Table. Expected deviation of an estimated share of women

**Error rates and expected deviation of the estimated share of women (percentage points), by true share.**

| Group | F→M (a) | M→F (b) | True share 10% | 30% | 50% |
|---|---|---|---|---|---|
| All countries | 3.74 | 1.99 | +1.41 | +0.27 | −0.88 |
| Western group | 1.63 | 0.96 | +0.70 | +0.18 | −0.34 |
| Other countries | 7.72 | 3.89 | +2.73 | +0.41 | −1.92 |

Rates of Table 2 (gold standard, no country declared).

The second table reports the test of the correction with validation samples of realistic size. The two error rates were estimated on 200, 500 or 1,000 persons drawn without replacement from the population; the correction was applied to populations of 2,000 persons drawn with replacement from the remaining persons at the true share indicated; 500 repetitions. Values are root mean square errors of the estimated share (percentage points), without and with the correction.

**Root mean square error of the estimated share of women, without correction / with correction, by size of the validation sample.**

| Population | True share | Without correction | 200 validated | 500 validated | 1,000 validated |
|---|---|---|---|---|---|
| All countries | 10% | 1.45 | 1.45 | 0.84 | 0.65 |
| All countries | 30% | 0.45 | 1.29 | 0.80 | 0.66 |
| All countries | 50% | 0.96 | 1.30 | 0.88 | 0.67 |
| Western group | 10% | 0.74 | 0.90 | 0.65 | 0.48 |
| Western group | 30% | 0.30 | 0.82 | 0.59 | 0.44 |
| Western group | 50% | 0.41 | 0.85 | 0.59 | 0.46 |
| Other countries | 10% | 2.77 | 2.06 | 1.42 | 1.03 |
| Other countries | 30% | 0.63 | 1.87 | 1.34 | 0.94 |
| Other countries | 50% | 1.99 | 2.02 | 1.38 | 1.03 |
| Italy | 10% | 0.51 | 0.82 | 0.50 | 0.43 |
| Italy | 30% | 0.32 | 0.68 | 0.43 | 0.35 |
| Italy | 50% | 0.19 | 0.61 | 0.40 | 0.35 |
| United States | 10% | 1.35 | 1.31 | 0.91 | 0.77 |
| United States | 30% | 0.47 | 1.22 | 0.81 | 0.73 |

| Population | True share | Without correction | 200 validated | 500 validated | 1,000 validated |
| --- | --- | --- | --- | --- | --- |
| United States | 50% | 0.83 | 1.28 | 0.84 | 0.80 |
| Japan | 10% | 3.66 | 2.73 | 1.88 | 1.63 |
| Japan | 30% | 0.66 | 2.48 | 1.79 | 1.52 |
| Japan | 50% | 3.76 | 2.74 | 1.98 | 1.71 |
| South Korea | 10% | 6.14 | 3.44 | 2.47 | 2.05 |
| South Korea | 30% | 1.52 | 3.11 | 2.25 | 1.88 |
| South Korea | 50% | 3.55 | 3.22 | 2.36 | 1.97 |
| China | 10% | 11.10 | 5.61 | 4.36 | 3.69 |
| China | 30% | 2.15 | 5.40 | 3.89 | 3.33 |
| China | 50% | 7.25 | 5.68 | 4.08 | 3.57 |

The value without correction is the mean of the three runs, which differ only by sampling.